\documentclass[conference]{IEEEtran}
\IEEEoverridecommandlockouts
\usepackage{amsmath,amsfonts}

\usepackage{algorithm}
\usepackage{algorithmic}
\usepackage{amssymb}
\usepackage{multirow}
\usepackage{listings}%
\usepackage{tabularx}
\usepackage{textcomp}
\usepackage{stfloats}
\usepackage{url}
\usepackage{verbatim}
\usepackage{amsthm}
\usepackage{graphicx}
\usepackage{bbm}
\usepackage{cite}
\usepackage{forest}
\usepackage{color}
\UseRawInputEncoding  
\usepackage{subcaption}
\usepackage{booktabs}
\usepackage{caption}
\usepackage{subcaption}

\usepackage[T1]{fontenc}
\usepackage{orcidlink}
\begin{document}
\title{Agentic Artificial Intelligence for Distributed Large Multimodal Models
}
\author{\IEEEauthorblockN{Zhuoyu Yao~\orcidlink{0009-0009-1665-7588}, \; Dong Yang~\orcidlink{0000-0002-9907-395X}, \;  Yue Wang~\orcidlink{0000-0002-3596-2280}, \; 
Yingshu Li~\orcidlink{0000-0002-1906-7112}, \; Zhipeng Cai~\orcidlink{0000-0001-6017-975X}}

\thanks{Zhuoyu Yao, Dong Yang, Yue Wang (corresponding author), Yingshu Li, and Zhipeng Cai are with the Department of Computer Science, Georgia State University, Atlanta, GA 30303, USA. } 

}

\maketitle

\begin{abstract}

The growing demand for AI assistants in Internet of Things systems is driving large multimodal models (LMMs) from the cloud to the network edge for low-latency, trustworthy, and personalized services. However, current LMM-based agents are not yet ready for such services, as their fixed, single-round workflows lack self-reflection and cannot optimize solutions in dynamic environments. Moreover, the largely increased number of model parameters, 
expanding key-value cache, and high-dimensional multimodal inputs of LMMs create computing, memory, and communication bottlenecks over resource-constrained networks. This article reviews the existing and potential solutions and technical challenges of edge LMM deployment and presents agentic reinforcement learning (RL) as a controller for accelerating LMM learning and inference. Through perception, reasoning, planning, memory, and self-reflection, distributed agentic RL who can learn from the outcomes of its own decisions, jointly coordinates multimodal encoding, model deployment, communication design, resource allocation, and task scheduling over dynamic, multi-agent, heterogeneous networks. We first introduce edge LMMs, next review the key deployment issues, 
then investigate agentic RL control schemes for improving LMMs and supporting their distributed implementation, and finally 
outline open challenges and future research opportunities.

\end{abstract}


\section{Introduction}
\label{sec:intro}

\begin{figure*}[!t]
  \centering
  \includegraphics[width=0.95\textwidth]{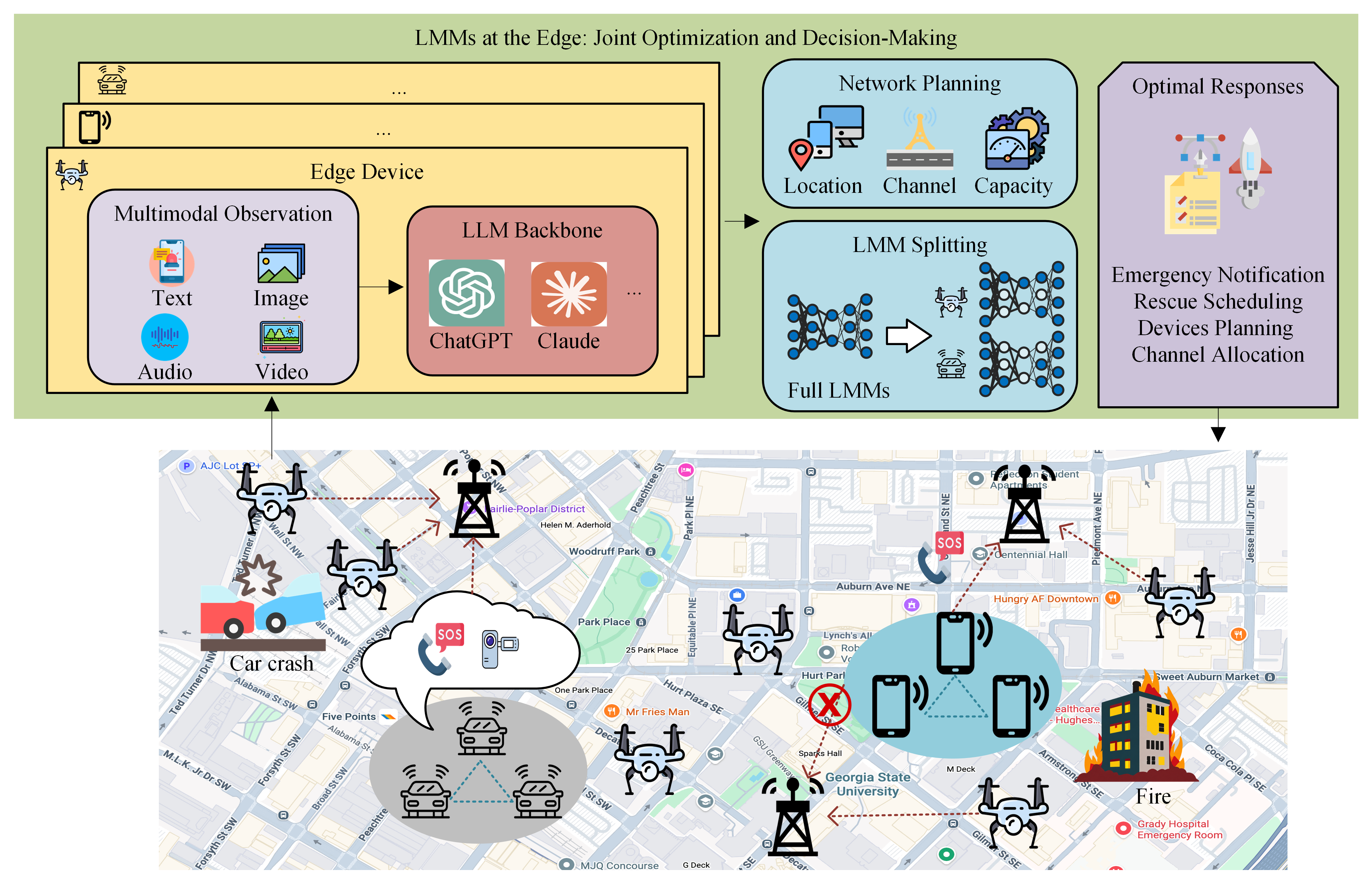}
  \caption{Workflow of edge LMM deployment in an emergency rescue scenario: Distributed LMMs process multimodal data to support timely emergency notifications and rescue scheduling, while a joint optimization mechanism coordinates LMM placement across drones, vehicles, and smartphones, together with wireless network planning and computing and storage resource allocation.}
  \label{fig:background}
\end{figure*}

With the rapid development of Internet-of-Things (IoT) technologies and infrastructure, the proliferation of edge networks and the exponential growth of sensing data 
are pushing technological transformation across a broad range of applications, including smart homes, intelligent transportation, industrial automation, and emergency response~\cite{chen2026survey}. 
Consequently, 
the growing diversity of multimodal data is driving the development of 
artificial intelligence (AI) tools capable of 
reasoning over and responding to text, images, videos, and other input modalities, 
fueling the emergence 
of large multimodal models (LMMs) that support reliable and trustworthy intelligent services. 
Meanwhile, empowered by the widespread adoption of large language models (LLMs) and the increasing demand for multimodal capabilities in real-world applications, LMMs have become a major focus of both academic research and commercial development.
\textcolor{black}{For instance, LMMs can analyze production lines and interpret multimodal equipment telemetry to anticipate possible failures, while LMM-enabled autonomous driving systems process multi-sensor streams to support real-time perception and control decisions~\cite{chen2026survey}. }
Fig.~\ref{fig:background} illustrates a representative application of edge LMMs, 
highlighting the limitations of centralized deployment in meeting
the demands of emerging intelligent services, 
where  large model sizes and substantial computational requirements of LMMs confine their execution to centralized cloud servers, leaving edge devices to perform simply as multimodal sensors that continuously collect and upload raw observations.
As a result, this centralized architecture fails to meet the low-latency and high-reliability requirements. 

\textcolor{black}{Moving an LMM to the edge shortens its distance to the data, but not necessarily its distance to the service. 
Emerging IoT services demand more than fast and reliable responses, and they also require intelligent capability of perceiving their surroundings, reasoning about complex situations, and taking appropriate actions. 
As illustrated in Fig.~\ref{fig:background}, an edge LMM service for emergency response is supposed to 
perceive the scene of a car crash, reason about the situation, and make quick and appropriate actions. 
This capability can be provided by an {AI agent} that integrates an LLM 
into a perception-reasoning-action loop to deliver low-latency, task-oriented responses to user queries~\cite{jiang2026large}. 
However, conventional AI agents typically rely on 
fixed, single-round, human-designed workflows and have 
limited evaluation and tool-use capabilities, preventing them 
from meeting complex service demands.
Thus, 
 LMM-based agents are often unable to efficiently optimize solutions and operate effectively in dynamic environments~\cite{ref12}. 
 Filling this gap calls for a transition from conventional 
AI agent to {Agentic AI}, which autonomously 
plans and adapts its multi-step workflow, 
reflects on its own responses, and flexibly leverages  
tools to improve decision-making. }

{\color{black}
Beyond these agent-level limitations, deploying LMMs at the edge further introduces three fundamental challenges. }
First, 
limited memory and computational capacity constrain inference on resource-limited edge devices, particularly when processing multimodal inputs. 
For example,
a drone cannot hold a full LMM,
the key-value (KV) cache grows significantly 
with 
video frame and 
generated token, and autoregressive decoding 
places substantial demands on mobile processors.
Existing approaches, including post-training quantization, token pruning, and KV-cache management, seek to reduce model size, token-processing overhead, and cache footprint and memory requirements~\cite{li2025kv}. 
However, these techniques offer only partial relief, since substantial computational and memory demands remain for resource-intensive multimodal workloads and long-context inference.
Second, 
large communication overhead poses a major challenge to distributed edge LMM serving, which requires frequent data transmissions to maintain consistency across model components and support low-latency responses. 
Such exchanges are constrained by fluctuating wireless channel conditions and limited communication resources. 
\textcolor{black}{Although adaptive layer splitting~\cite{chen2025adaptive} and advanced wireless design~\cite{yang2026comprehensive} reduce feature-transmission and model-update overhead, existing offline policies still lack the self-reflection and adaptability needed to respond effectively to time-varying wireless environments.}
Third, in the absence of a centralized controller, distributed deployment encounters heavy coordination and orchestration overhead 
for task scheduling, resource allocation, and cross-node collaboration among heterogeneous edge nodes~\cite{yao2025multi}. \textcolor{black}{While model splitting and computation offloading partition the large model backbones across resource-constrained IoT devices to enable 
stable distributed deployment, each device pursues its own latency, energy, or service-quality objectives, 
leading to additional scheduling overhead for global consistency and group collaboration. Reconciling these competing objectives demands repeated information exchange among nodes, and the overhead must be carefully controlled. In practice, such customized designs are vulnerable to invalid responses to unexpected objectives under dynamic conditions.}

\begin{figure*}[t]
\centering
\begin{forest}
  for tree={grow'=east, font=\footnotesize, text=black, draw, rounded corners=2pt, inner sep=2.5pt, align=left, l sep=14pt, s sep=2.5pt, edge={thin}}
  [{Relevant literature}, fill=gray!15
    [{Edge intelligence}
      [{Architectures and frameworks of edge AI~\cite{yao2026generative}}]
      [{Communication-efficient edge AI~\cite{yang2026comprehensive}}]
      [{Efficient and robust edge AI~\cite{yao2025multi}}]
    ]
    [{Edge LLM/LMM deployment}
      [{Edge multimodal models: compression and applications~\cite{chen2026survey, ref02}}]
      [{Mobile edge intelligence for LLMs~\cite{chen2025adaptive, ref07}}]
      [{Edge LLM acceleration~\cite{li2025kv, chen2024image, wang2026dynamic}}]
    ]
    [{RL-based network control}
      [{Deep RL in networking~\cite{luong2019applications}}]
      [{LLM-based RL for task offloading~\cite{yang2026multi}}]
    ]
    [{Agentic AI}
      [{Agentic RL for LLM intelligence~\cite{ref12}}]
      [{Agentic AI for intelligent communications~\cite{jiang2026large}}]
    ]
    [{\textbf{This article:} agentic RL control of edge LMM deployment: a general controller}, fill=black!10, draw=black]
  ]
\end{forest}
\caption{\textcolor{black}{Existing literature related to edge LMM deployment.}}
\label{fig:surveys}
\end{figure*}
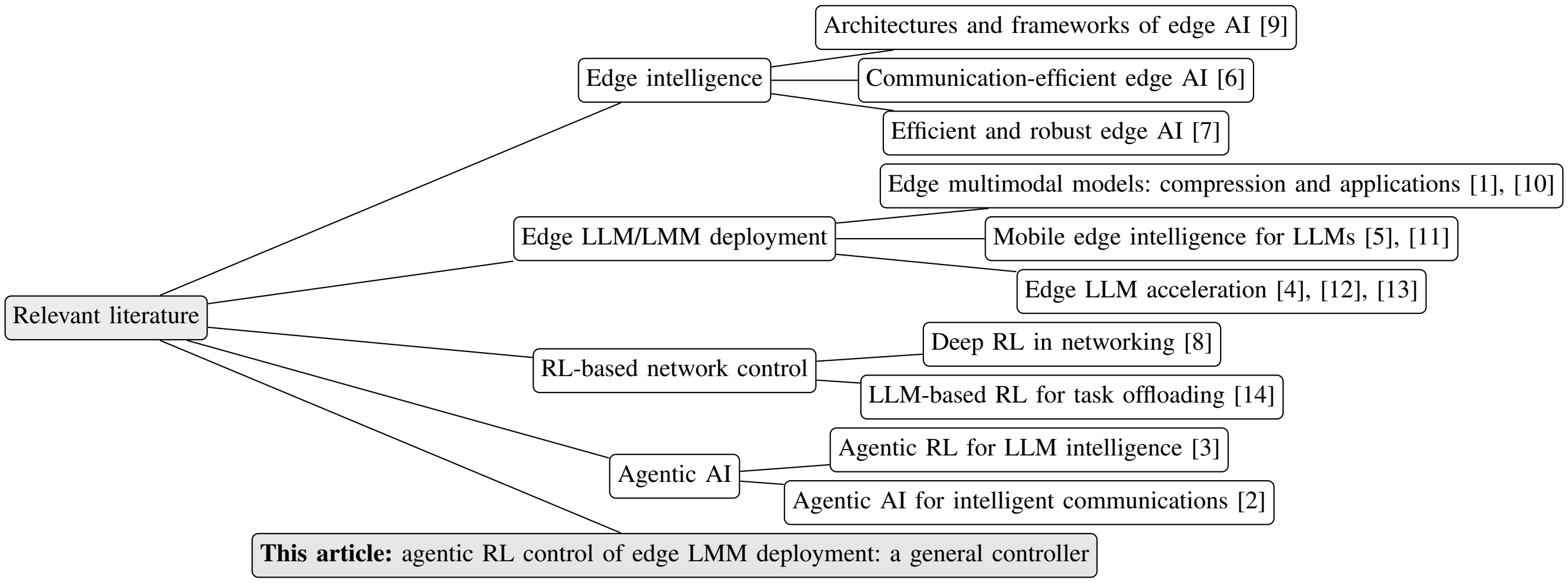

Since multimodal workloads remain largely underexplored in the edge LLM literature, existing adaptation and modality-aware offloading mechanisms are often tailored to specific deployment settings and may generalize poorly in dynamic operating scenarios. \textcolor{black}{To address the aforementioned challenges, this article introduces a new perspective of agentic AI for distributed LMM: it can be formulated as a sequential decision-making problem to accelerate LMM inference and learning over resource-constrained edge networks, in which an agentic AI controller continuously collects global observations, reasons over measurements and self-evaluations to obtain solutions, and implements them with the available tools. As a general controller rather than a customized design for a single aspect, the agentic AI controller performs autonomous, goal-directed behavior over multiple steps, combining planning, tool use, memory, and self-reflection. For instance, the agentic AI-empowered emergency rescue system can handle more complex tasks through joint optimization: it fuses drone videos, SOS calls, and link measurements into an emergency notification and a rescue plan, and self-optimizes them through efficiency evaluations, environment monitoring, LMM redeployment, and resource allocation across distributed IoT devices. To realize such a controller, we adopt agentic reinforcement learning ({agentic RL}), which trains agents in temporally extended, partially observable decision processes so that planning, tool use, memory budget, and self-reflection are more efficiently learned from experience~\cite{ref12}. RL can learn policies directly from the measured outcomes of continuous decision-making, so that it can pursue long-term performance in an uncertain environment where traditional optimization systems and heuristics struggle~\cite{luong2019applications}. Unlike conventional deep RL for edge resource management which typically provides an objective-specific policy, agentic RL aims at a dynamic policy that collects global observations, plans over multiple steps, uses tools, and can accommodate new objectives without requiring redesign. 
Agentic RL not only improves the solutions of LMMs through self-reflection, but also jointly optimizes the deployment of edge LMMs and the operation of IoT devices.} \textcolor{black}{Fig.~\ref{fig:surveys} categorizes the existing literature into four areas: edge intelligence, edge LLM and LMM deployment, RL-based network control, and agentic AI. To the best of our knowledge, no existing work has explored  
agentic RL as a unified 
controller for improving and managing  edge LMM 
deployment, which is the focus of this article.} 

To fill this gap,
we provide a comprehensive review of LMM deployment over resource-constrained networks and explore agentic RL as a unified approach to improving the efficiency, robustness, and adaptability of edge LMM deployment. 
Our main contributions are summarized as follows: 

\begin{itemize}
  \item \textbf{An overview of 
  LMMs in edge-computing regimes:} 
  We introduce the fundamental architecture of LMMs, examine four representative edge deployment paradigms, and investigate key techniques for efficient networked deployment and control.
  \item \textbf{A systematic review of 
  key issues in edge LMM deployment:}
  We identify five major issues and discuss representative solutions, their technical merits, and their remaining limitations. 
  \item \textbf{A unified agentic AI framework for efficient, robust, and adaptive edge LMM inference: }  
  We formulate control and deployment decisions as interconnected subtasks within an agentic RL control loop and connect this framework to state-of-the-art techniques in resource-constrained edge environments.
  \item \textbf{Open challenges: } 
\textcolor{black}{We discuss open 
challenges across different levels: model-level challenges of memory- and communication-efficient LMMs, network-level challenges of distribution shift and heterogeneity, control-level challenges of lightweight control and reward design, and system-level challenges of security and trust.}
\end{itemize}

\section{LMMs in Edge Computing}
\label{sec:preliminaries}

LMMs have become central to mainstream AI services, where major AI assistants 
such as ChatGPT and Claude can process 
images, documents, video frames, and audio signals alongside text, 
enabling more comprehensive and context-aware responses. 
A typical LMM consists of three key components.
First, modality-specific encoders transform multimodal input into numerical representations.
Second, a lightweight projector maps these representations into the embedding space of the language model.
Third, an LLM backbone jointly reasons over the projected multimodal tokens and textual prompts to generate output responses~\cite{ref03}. 
LMM inference generally proceeds 
in two phases with different computational cost profiles. In the 
prefill phase, 
the model processes the complete input prompt in parallel.
During the subsequent decoding phase, output tokens are generated sequentially.
It is worth noting that 
accessing model weights and maintaining the continuously expanding KV cache account for substantial computational and memory overhead.
Multimodal inputs further increase 
the prefill cost of the first phase since visual inputs unfold into large numbers of visual tokens. Even worse, video input accumulates this tokenization cost across multiple frames. 
Existing studies have shown that a substantial fraction  
(around 50\%) of visual tokens can be pruned with negligible accuracy loss, indicating that 
multimodal token expansion can be actively optimized rather than treated as a fixed 
one~\cite{chen2024image}.

With the demand for timely and personalized advanced services, deploying LMMs at the edge has become an increasingly common practice. 
Four representative deployment paradigms have been developed, 
as summarized in Tab.~\ref{tab:paradigms}: on-device deployment, split device-edge inference, device-edge-cloud collaborative serving, and federated adaptation. 
In on-device deployment, distilled and quantized models execute directly on edge devices, enabling offline services without continuous network connectivity~\cite{ref02}.
Split device-edge inference divides the model across wireless links, typically placing the early layers on the devices and the remaining layers on a nearby edge server. Thus, this approach allows 
resource-constrained devices 
to access large model 
backbones while reducing the local computing and memory requirements~\cite{ref07}. 
Device-edge-cloud collaborative serving generalizes this architecture 
across three tiers, allowing requests and model components to be dynamically distributed according to latency, capacity, and quality-of-service requirements. 
Volunteer variants aggregate idle resources from multiple participating devices instead of relying on a single edge server. 
In contrast, federated adaptation exchanges only model updates and retains raw data locally, thereby keeping LMM personalization without sharing private user data. 
These paradigms are not mutually exclusive: a deployment may split inference while federating adaptation. Each paradigm shifts a coordination burden to the network that a traditional cloud-only deployment never incurs.


\textcolor{black}{Distributed deployment enhances resource and data efficiency but raises three concerns, which are particularly severe for LMMs because of their large parameter scale, multimodal inputs, and autoregressive generation: the wireless communication bottleneck, limited edge capacity, and the control and scheduling of shared resources. The last requires deciding whether a central controller or the nodes themselves allocate resources, and coordinating competition and cooperation among devices, edge servers, and cloud platforms~\cite{ref07}.}

Each paradigm retains inherent limitations: on-device models offer lower capacity and quality than cloud-scale ones, and split inference hinges on a stable wireless link, so its latency is vulnerable to bandwidth fluctuations and channel degradation~\cite{chen2025adaptive}. A strategy that is effective under one network condition may quickly become suboptimal as channel quality, workload demand, or device availability changes, and both split inference and federated adaptation turn serving into a coordination problem among heterogeneous, potentially competing nodes. 
Furthermore, the control mechanism itself consumes computing, storage, and communication resources.
Currently, the trade-offs are managed through manually designed policies or configurations optimized offline for a specific operation condition. 
Token budgets, client selection strategies, model partition points, and request schedules are often fixed at deployment time or independently tuned, limiting their ability to adapt to dynamic network states and diverse service requests. 
In this sense, intelligent agents may offer a promising alternative to static control 
with continuous, adaptive, and coordinated decision-making, thereby enabling more responsive and resource-efficient edge LMM services. 


\begin{table*}[!t]
  \centering
  \caption{Comparison of four deployment paradigms for LMMs at the edge, in terms of their characteristics, advantages, limitations, Deploy. cost: deployment cost, stability, Infer. perf.: inference performance, and Network dep.: network dependence. Mod.: moderate. Opti.-dep.: Optimization dependence. 
  The inference performance of federated adaptation of edge LMMs depends on both the underlying LMMs deployment architecture and federated optimization.}
  \label{tab:paradigms}
  \footnotesize
  \setlength{\tabcolsep}{4pt}
  \renewcommand{\arraystretch}{1.15}
  \begin{tabular}{%
    >{\raggedright\arraybackslash}p{1.6cm}
    >{\raggedright\arraybackslash}p{2.6cm}
    >{\raggedright\arraybackslash}p{2.9cm}
    >{\raggedright\arraybackslash}p{3.4cm}
    >{\centering\arraybackslash}p{1.25cm}
    >{\centering\arraybackslash}p{1.25cm}
    >{\centering\arraybackslash}p{1.25cm}
    >{\centering\arraybackslash}p{1.25cm}}
    \toprule
    & & & & \multicolumn{4}{c}{\textbf{Qualitative assessment}} \\
    \cmidrule(l){5-8}
    \textbf{Paradigm} & \textbf{Characteristics} & \textbf{Pros} &
    \textbf{Cons} & \textbf{Deploy. cost} & \textbf{Stability} &
    \textbf{Infer. perf.} & \textbf{Network dep.} \\
    \midrule
    On-Device &
    Serves locally and offline &
    No network dependence \newline Privacy preservation &
    Bounded by device capacity; \newline
    Degraded service quality &
    Low & High & Low--Mod. & None \\
    \addlinespace
    Device-Edge &
    Offloading later layers to the edge server &
    Less local memory and compute needs; &
    Link-dependent; \newline latency-bound &
    Mod. & Low--Mod. & Mod.--High & High \\
    \addlinespace
    Device-Edge-Cloud  &
    Request  rotation; \newline  resource management&
    Scalable quality \newline
    Balanced latency, quality, and cost &
    Highest overhead; \newline
    cloud-dependent structure &
    High & Mod. & High & High \\
    \addlinespace
    Federated Adaptation &
    Personalized service &
    Preserves privacy \newline
    Communication-efficient  &
    Heterogeneity; \newline
    Client scheduling overhead \newline
    Slower convergence  &
    Mod.--High & Mod. & Opti.-dep. & Periodic \\
    \bottomrule
  \end{tabular}
\end{table*}

\section{Key Issues in LMMs at the Edge}
\label{sec:issues}


The preceding discussion highlights the importance of effective control strategies for edge LMM deployment. \textcolor{black}{Since this article targets the networking design of edge LMMs, Section~\ref{sec:issues} covers five key issues in edge LMM deployment and summarizes representative directions pursued by existing studies. These issues fall under the three edge-side challenges of memory and computing, communication efficiency, and control overhead, which largely determine the quality, efficiency, and reliability of edge LMM services. The workflow limitations of LMM-based agents are addressed by the agentic RL controller. The issues form three groups: LMM-oriented (the KV cache); network-oriented (competition and cooperation); and edge-inherent but aggravated by LMMs~\cite{yao2026generative}, namely limited edge capacity, communication overhead, and heterogeneity.  }


\textbf{KV cache:}  \textcolor{black}{The key-value (KV) cache, inherited from LLM serving, imposes a heavier burden on LMMs than on conventional LLMs~\cite{li2025kv}: an image becomes hundreds of visual tokens and video adds tokens frame by frame, so visual entries dominate the cache before generation begins. 
An overwhelmed cache stalls generation on memory traffic, and clearing it truncates the session's history, degrading quality on long-horizon requests. 
Existing work offloads inactive blocks to CPU memory or flash, quantizes or shares cached entries, evicts entries unlikely to be attended again, and reuses blocks across requests with common prefixes~\cite{li2025kv} or, in multimodal systems, repeated images, but each consumes another resource, and reuse is beneficial only when requests share common content.} 

\textbf{Competition and cooperation: } 
\textcolor{black}{Edge LMM serving is inherently a multi-agent problem, as in other distributed systems: many devices issue multimodal requests over shared wireless and computing resources, and pooling idle resources lets them run larger backbones that no single device can support. 
Yet aggressive offloading by one device lengthens queues and narrows the bandwidth left for others, and per-layer synchronization lets one slow device or link bottleneck the group, so a locally beneficial decision may degrade overall performance. 
Existing studies use hierarchical orchestration, which exploits idle capacity across devices at the cost of synchronization traffic and routing complexity, and incentive mechanisms, which address participation willingness rather than overall efficiency. However, both treat cooperation and competition separately and may miss how one device's decisions reshape the conditions of all others.}

\textbf{Communication overhead: } 
\textcolor{black}{As in federated learning, distributed LMMs rely on the contended wireless link on every request: split inference transmits intermediate activations, federated adaptation exchanges model updates, and multimodal prompts enlarge payloads with high-dimensional visual or audio features. 
Transmissions under fading, mobility, and blockage let communication dominate latency and energy, leading to outdated response and 
degraded service quality. 
To mitigate latency, partitioning trades device computation for fewer transmitted bytes, activation compression can cost more latency than the transmission it saves, and semantic communication trades fidelity for bytes at an input-dependent accuracy risk.}

\textbf{Device and input heterogeneity: } \textcolor{black}{Heterogeneity in edge LMM deployment arises from 
both device-level differences in 
distributed learning and 
LMM-specific workload differences: 
devices differ in accelerators, memory, and power, while non-independent and identically distributed (non-i.i.d) inputs range from a text query to a multi-frame video. 
A configuration profiled on specific device or workload yields biased representations and poor service quality. 
 Among existing solutions, capacity homogenization assigns each device a reduced precision or sub-model, relaxed synchronization trades update staleness for throughput, and selection-based mechanisms trade coverage for efficiency~\cite{yao2025multi}. Each presumes a profile that holds still, yet devices may drop out, tasks drift, and the heterogeneity it measures drifts with them.}

\textbf{Limited edge capacities: } 
\textcolor{black}{As in other edge workloads, devices cannot support 
the computation demands of 
full LMM inference: 
a full-scale backbone exceeds what one device can execute or runs at latency no interactive service tolerates. To mitigate these limitations, backend offloading dispatches operators to the NPU, GPU, and CPU according to hardware affinity, but this approach introduces portability and scheduling overhead. 
Computation reduction techniques, such as token pruning, activation sparsity, speculative drafting, reduce computational demands but may introduce accuracy trade-offs. 
On the other hand, server offloading shifts the computational burden to the wireless link, consuming  scarce resource.} 

\textcolor{black}{The five issues weigh differently across modalities. 
The encoding of multimodal inputs incurs varying memory and communication costs, depending on the modality: 
text typically yields tens of tokens, an image produces hundreds of tokens 
(e.g., 576 tokens for a 336$\times$336 image with 14-pixel patches), video incurs a tokenization cost proportional to the number of sampled frames, and audio generates tokens at a relatively fixed rate 
(approximately 25 tokens per second in some audio LMMs).  Encoder and prefill costs scale with the token count so that video inputs grow the KV cache and computational overhead. Moreover, the different message scales lead to synchronization challenges, which raise the scheduling overhead of the controller.} \textcolor{black}{For a detailed demonstration of relevant approaches, Tab.~\ref{tab:solutions} compares representative solutions by deployment paradigm, input modality, model type, control variable, objective, learning methods, evaluations, and limitations. Since most focus on specific tasks with  offline or local strategies, jointly adapting several knobs online under network dynamics remains open.}

\newcolumntype{C}[1]{>{\centering\arraybackslash}p{#1}}
\begin{table*}[t]

\caption{\textcolor{black}{Demonstration of representative solutions for edge LMM deployment. Issues: KV: KV cache; Comm.: communication overhead; Comp./Coop.: competition and cooperation; Cap.: limited edge capacities. Model-side: applicable under any paradigm. SFT: supervised fine-tuning; GRPO: group relative policy optimization.}}
\label{tab:solutions}
\centering
\color{black}
\scriptsize
\setlength{\tabcolsep}{2pt}
\renewcommand{\arraystretch}{1.2}
\begin{tabular}{C{0.115\textwidth}@{\hspace{8pt}}C{0.085\textwidth}C{0.075\textwidth}C{0.075\textwidth}@{\hspace{8pt}}C{0.11\textwidth}C{0.11\textwidth}C{0.085\textwidth}@{\hspace{8pt}}C{0.11\textwidth}C{0.115\textwidth}}
\toprule
 & \multicolumn{3}{c}{\textbf{Setting}} & \multicolumn{3}{c}{\textbf{Control design}} & & \\
\cmidrule(lr){2-4}\cmidrule(lr){5-7}
\textbf{Method (issue)} & \textbf{Deployment paradigm} & \textbf{Input modality} & \textbf{Model type} & \textbf{Control variable} & \textbf{Objective} & \textbf{Learning method} & \textbf{Evaluation} & \textbf{Limitation} \\
\midrule
\textbf{MiniCPM-V}~\cite{ref02}\newline(Cap.) & On-device & Multimodal\newline(image, text) & MiniCPM-V & None at run time\newline(static design) & GPT-4V-level quality on phones & Supervised pre-training & OpenCompass score;\newline hallucination rate & Static;\newline ignores link and device state \\
\cmidrule[0.25pt]{1-9}
\textbf{FastV}~\cite{chen2024image}\newline(Cap., KV) & Model-side & Multimodal\newline(image, video, text) & LVLMs & Visual tokens pruned after an early layer & FLOPs and latency;\newline small accuracy loss & Attention-based rule & Task accuracy;\newline FLOPs & Fixed rule;\newline not request- or link-aware \\
\cmidrule[0.25pt]{1-9}
\textbf{SCORE}~\cite{wang2026dynamic}\newline(Cap., KV) & Model-side & Multimodal\newline(video, text) & VLMs & Video tokens kept\newline(ratio user-set) & Accuracy under a token budget;\newline prefill speed & Group-wise RL & Accuracy retention;\newline prefill speedup & Ratio user-set;\newline no network or device awareness \\
\cmidrule[0.25pt]{1-9}
\textbf{Layer splitting}~\cite{chen2025adaptive}\newline(Comm., Cap.) & Device-edge & Text & LLMs & Split point & Performance vs.\newline computation load & Model-based RL & Inference performance;\newline computation load & LLM deployment only \\
\cmidrule[0.25pt]{1-9}
\textbf{COMLLM}~\cite{yang2026multi}\newline(Comp./Coop.) & Device-edge & Text & Qwen-7B/1.5B & Offloading target per task & Long-term latency;\newline load balance & SFT, then GRPO & Latency;\newline load-balance fairness & Offloading only;\newline simulation only \\
\cmidrule[0.25pt]{1-9}
\textbf{EdgeShard}~\cite{ref07}\newline(Cap., Comp./Coop.) & Device-edge-cloud & Text & Llama 2 series & Device selection;\newline layer-wise partition & Latency or throughput & Dynamic programming & Latency;\newline throughput & Only for offline profiling \\
\midrule
\textbf{Agentic RL controller}\newline(Sec.~IV) & Device-edge-cloud & Multimodal & LMMs & Knob control commands & Quality;\newline efficiency;\newline trustworthiness & Agentic RL & Design only & --- \\
\bottomrule
\end{tabular}
\end{table*}

\section{Agentic Reinforcement Learning for Edge LMM Control}
\label{sec:control}
The five issues discussed above are tightly coupled and collectively form a joint decision-making problem, because an effective deployment strategy depends on the incoming request, multimodal observations, device conditions, and network state at the time of service. \textcolor{black}{Fig.~\ref{fig:loop} illustrates the perception-reasoning-planning loop, in which the agentic RL controller replaces human intervention and uses multimodal encoders, the acceleration techniques (termed knobs), and memory-based self-reflection to derive an online scheduling strategy over resource-constrained networks. By invoking these knobs, it addresses the five issues in turn: cache management relieves the KV cache; model partitioning and token budgeting shift or shrink computation to fit limited edge capacities; resource allocation schedules bandwidth and power to curb communication overhead; task scheduling balances load among competing and cooperating nodes; and client selection and quantization match the work to heterogeneous, drifting devices. Since one knob often affects several issues, the controller selects them jointly.}

\subsection{The Closed Control Loop}

Compared with computationally intensive model-based optimization and rigid heuristic methods, RL agents can learn policies for high-dimensional and multi-objective services directly through interactions with the environment.
However, the  knobs that determine how an edge LMM operates are configured offline and remain fixed, 
forfeiting the adaptivity to the time-varying network environment and request shift. 
\textcolor{black}{To see what is new in agentic RL, consider the rescue scenario of Fig.~\ref{fig:background}: a drone starts streaming video while its uplink degrades and its battery drains. The conventional deep RL controller, such as the policy that adapts the split point to channel conditions~\cite{chen2025adaptive}, shows limited generalization with redesign requirements of fixed state-action pairs under a new objective or a new knob. The LLM-based agent~\cite{jiang2026large} is a more flexible function for different requests, such as traffic adjustment or calling an ambulance, with effective interpretation of multiple inputs, and uses memory. However, it is not trained on what its decisions cause within dynamic scenarios: it can schedule the request when the channel is congested under the catastrophe, but cannot reliably tell how long a new request must wait for a reliable response. Agentic RL is designed to close both gaps. Surpassing the LLM-based agent by learning from the outcomes of its decisions, it reads the multimodal situation and can take a new objective as an instruction and utilize a new knob, such as a token budget, as a tool, maintaining service quality without redesigning~\cite{yang2026multi}.}

\begin{figure*}[!t]
  \centering
  \includegraphics[width=\textwidth]{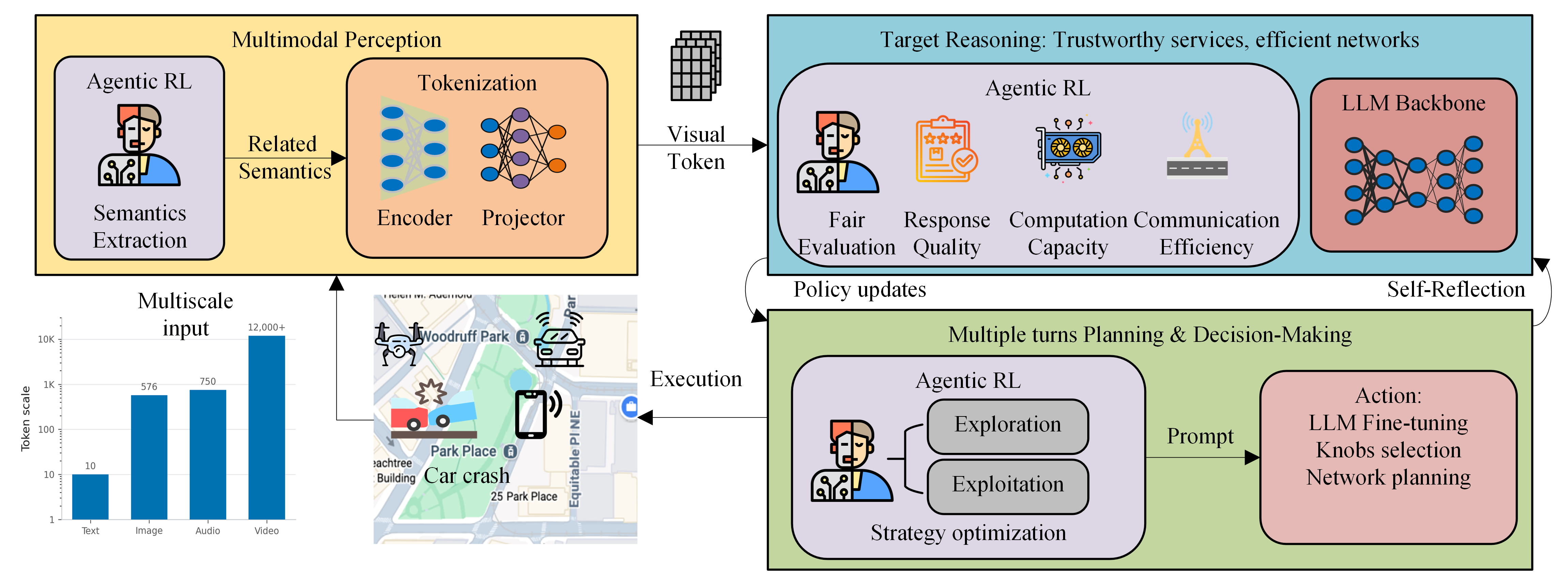}
  \caption{Agentic RL based control loop for edge LMM deployment. The controller prioritizes request-relevant semantics and iteratively performs service-oriented perception, reasoning, planning, action, and self-reflection. By jointly evaluating response quality, network conditions, and device states, it adaptively coordinates model splitting and fine-tuning, acceleration knobs, resource allocation, and network planning. \textcolor{black}{Multiscale input: token counts assumed for a short text query, a 336$\times$336 image with 14-pixel patches, 30 seconds of audio at about 25 tokens/second as in some audio LMMs, and a clip of about 21 sampled frames at 576 tokens each.}}
  \label{fig:loop}
\end{figure*}

The overall agentic RL control architecture is illustrated in 
Fig.~\ref{fig:loop}. 
\textcolor{black}{At each decision point, a lightweight controller observes the system, invokes a closed reasoning-planning loop to select actions over the knobs, executes them, and then judges the outcome against its memory. The loop is triggered by dynamic network observations and memory-based assessment rather than running continuously, which keeps the controller's own overhead low.} 

\textcolor{black}{\subsection{Formulation and Design of the Agentic RL Controller}}

A reliable and effective controller 
not only follows the principal closed loop, but also meets 
a few requirements imposed by the edge environments. First, the controller optimizes multiple objectives such as serving quality, computation cost and response latency to achieve 
a global optimum under partial observations. \textcolor{black}{The agentic RL controller {observes} delayed or noisy information of the network (link throughput, server queues, etc.), the devices (battery,  memory occupancy, etc.),  the workload (modality mix, operator priority, etc.), and response evaluations. Thus, the controller needs to record its recent decisions and their outcomes for reliable decision-making.} 
\textcolor{black}{The controller's policy, which aims at a trustworthy solution for requests under efficient edge LMM deployment, is trained offline on logged traces and adapted online through lightweight components, with each update checked before it replaces the running policy. Second, the reward design should be scalable to new requests and adaptive for priority scheduling. The reward credits task quality and charges for latency, control overhead, transmitted bytes, reconfiguration, and unfairness across participants to ensure 
consistency, trustworthiness and efficiency of edge deployments. 
Competing objectives are managed through the self-adaptation of priority optimization with three types of executor tiers: a slow tier for enforcing hard constraints (such as device memory, timeliness of response, etc.), a middle tier for managing moderate trade-offs (such as communication preference, tool-use scheduling, etc.) and another fast tier for handling soft objectives (such as quality estimation, network evaluation, etc.) respectively. } Third, the controller must be lightweight and make real-time decisions, \textcolor{black} {since agentic RL adds overhead as multi-turn reasoning and global policy updates inevitably raise computation cost and latency. The RL design therefore stays small: the state covers only network, device, workload, and evaluation measurements. Actions are discrete commands for knob execution, such as multimodal input tokenization, model partition, federated adaptation, resource allocation, or memory update. Using these tools requires declared operating ranges and a well-designed timeline to ensure timely responses.}

\textcolor{black} {To illustrate how these rules run in practice, consider the system of Fig.~\ref{fig:background} in a flood: frequent phone calls congest the wireless channel, and a base station loses power. Triggered by the highest-priority requests, the controller reasons that SOS audio is more urgent than other messages. The slow tier activates the LLM layers pre-loaded on base stations outside the flooded area; lets more drones fly into this area and run the vision encoder and token pruning on board for effective catastrophe perception; and freezes the encoder and backbone so that resources serve rescue planning rather than model adaptation. The middle tier keeps valuable information and redesigns the LMMs deployment to maintain 
consistency during station failures. The fast tier prioritizes 
SOS audio, scheduling the wireless communication, planning rescue vehicle routes and broadcasting disaster warnings. To keep its own overhead from offsetting the gains, the controller reasons only when necessary: it is invoked by events such as urgent calls or link changes, spends a short reasoning budget on routine requests, and updates its policy only when the expected gain clearly exceeds the update cost, which the reward also charges. }  

\subsection{State-of-the-Art Solutions}

\textcolor{black}{Recent work provides building blocks of such a controller; to our knowledge, none yet closes the full loop.}

\textbf{Agentic RL for perception:} Agentic RL lets the controller adapt what the LMM perceives to the request. SCORE trains a lightweight policy with group-wise RL to decide which video tokens to keep from inter-frame changes\textcolor{black}{, and is reported to retain 99.5\% of performance at 10\% token retention with a 16$\times$ prefill speedup}~\cite{wang2026dynamic}. Unlike a fixed attention-based rule such as FastV~\cite{chen2024image}, the selection policy is learned from task feedback, although the retention ratio is still set by the user; choosing that ratio per request and per link is the knob an agentic controller would add.

\textbf{Agentic RL for reasoning and planning:} \textcolor{black}{The hardest decisions in edge LMMs are sequential: choosing the device-edge split, scheduling federated fine-tuning, and re-planning resource allocation as the wireless channel drifts. 
The controller's memory of its past actions and their outcomes helps it evaluate service quality consistently, 
reuse experience across similar requests, and schedule the next request properly. COMLLM, a language model trained with supervised fine-tuning and then RL against a look-ahead reward, chooses the offloading target for each arriving task while accounting for future queue dynamics, and transfers to larger, unseen topologies without retraining~\cite{yang2026multi}. Individual solutions of network heterogeneity already exist, such as adaptive layer splitting ~\cite{chen2025adaptive} and worker selection under non-i.i.d. data~\cite{yao2025multi}.}

\section{Open Challenges and Future Directions}

\label{sec:challenges}
\textcolor{black}{We organize the open challenges into four levels and provide at least one direction for each: model-level challenges concern the served LMM, network-level challenges the wireless and device environment, control-level challenges the agentic RL controller, and system-level challenges the trust and security of the whole service.}







\textcolor{black}{\subsection{Model-Level Challenges}
}
\textbf{Memory- and communication-efficient LMMs:} \textcolor{black}{Two model-level objects strain edge memory and links: tokenized multimodal input~\cite{li2025kv} and the communication overhead of keeping edge LMMs globally consistent. Token pruning~\cite{chen2024image, wang2026dynamic} reduces the token count, but joint token compression and coding trade accuracy for improved efficiency. Model updates require frequent uploads from every device~\cite{yao2026generative}, which the efficient communication scheme~\cite{yang2026comprehensive} can mitigate, but at the cost of added overhead on global control. Progress requires token and parameter efficiency co-designed with the channel and the task, without degrading accuracy or safety alignment.}

\begin{figure}[tb]
  \centering
  \includegraphics[scale=0.45]{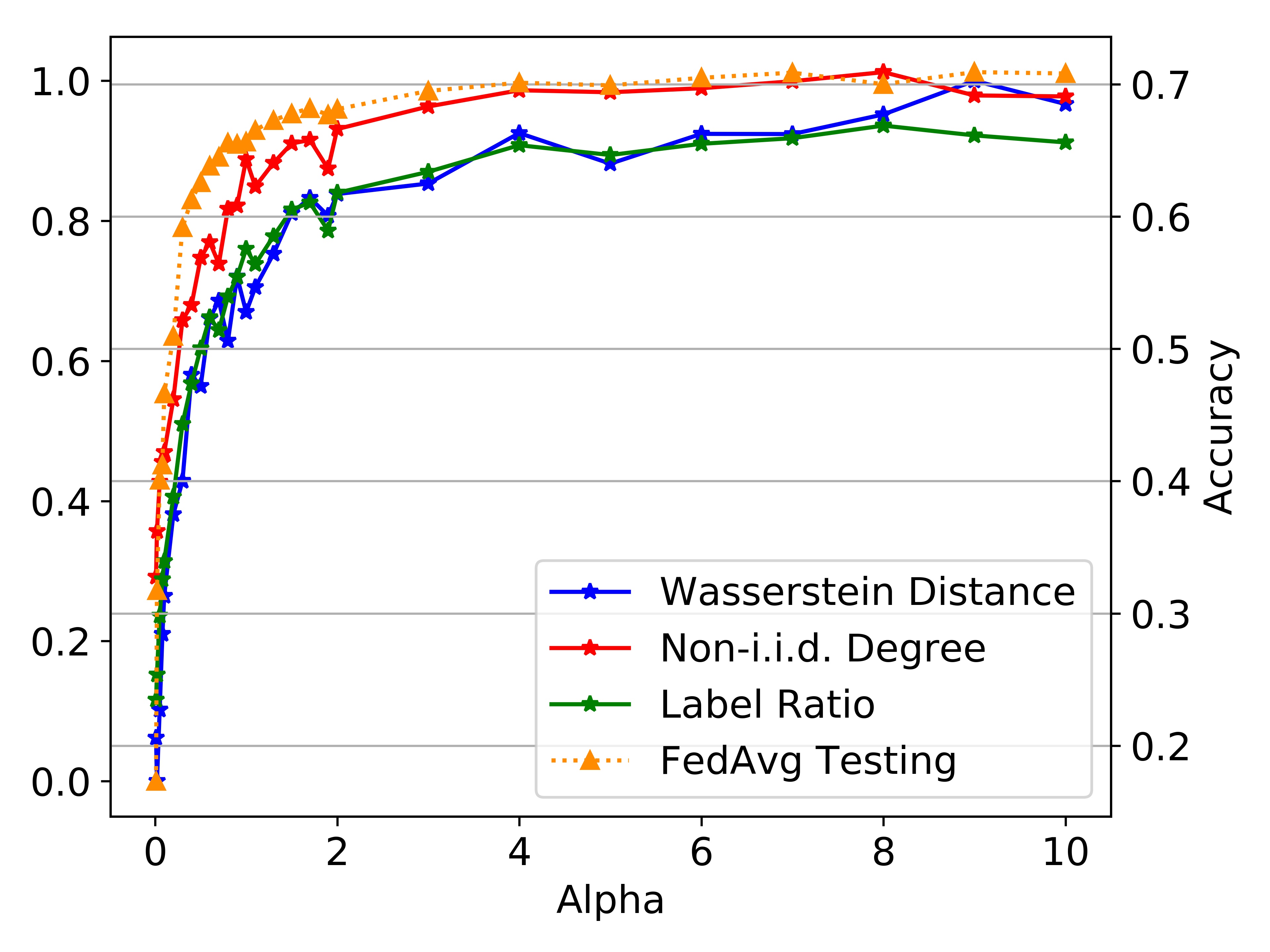}
    \caption{Quantification of data heterogeneity on image classification. \textcolor{black}{It illustrates the distribution shift challenge of distributed control and a reliable drift measurement for the controller's observation stage.} Left axis: normalized heterogeneity metrics (Wasserstein distance, non-i.i.d. degree, label ratio); right axis: FedAvg test accuracy.  }\label{fig:non-iid-degree}
\end{figure}

\textcolor{black}{\subsection{Network-Level Challenges}
}
\textbf{Distribution Shift and Device Heterogeneity:} Heterogeneity and distribution shift are inherent features of edge networks. A network controller constantly faces shifting tasks, swinging bandwidth, fluctuating traffic, and degrading device capacity. Thus, a design profiled for specific scenarios yields biased representations and unstable performance in dynamic networks. Moreover, the lack of fair heterogeneity evaluation exacerbates the difficulty of mitigating performance degradation, leading to hallucinations or missed detections of response and biased network planning. \textcolor{black}{Progress requires robustness at each stage of the control loop: detecting out-of-distribution channels or request mixes at observation, for which the non-i.i.d. degree below represents an example; estimating uncertainty at planning, for instance by the disagreement among sampled plans, and falling back to the last known-good configuration when it is high; and constraining exploration with action masks and simulated rehearsal before online trials~\cite{ref12}.} For instance, our previous work~\cite{yao2025multi} reveals that heterogeneous input at the edge degrades robustness and provides a metric for quantifying data heterogeneity, as illustrated in Fig.~\ref{fig:non-iid-degree}.

\textcolor{black}{\subsection{Control-Level Challenges}
}

\textbf{Lightweight control:} \textcolor{black}{An agentic RL controller inherently introduces 
overhead through its multi-turn reasoning-planning and self-adaptive perception, and the distributed deployment exacerbates the workload with global consistency and communication scheduling. Thus, a lightweight design is required for efficient services and a manageable computational workload on edge devices. 
Recent work trains agents to decide when to re-plan and to trade latency against success~\cite{ref12}. Bounding this overhead under wireless constraints remains open, calling for event-triggered invocation, learned reasoning budgets, and update triggers that weigh gain against cost.}

\textbf{Reward design:} \textcolor{black}{Since the controller gains a reward only after a full deployment cycle, 
the sparse, delayed final reward reflects the performance of the entire policy chain
rather than specific actions. The residual difficulty lies in conflicting objectives and the reliability of proxy rewards based on human feedback, since task accuracy has no online ground truth and the evaluation signal remains delayed. Candidate rewards include a weighted sum of quality, latency, energy, and bytes with constraint penalties, constrained formulations with hard budgets, and dense systems metrics as shaping signals, much as process rewards ease credit assignment in agentic RL. Without ground truth, quality can be estimated online by comparing compressed and full models on a sample, by the self-consistency of sampled responses, by task verifiers or a judge model, and by user feedback, while probes with known answers and random audits guard against reward gaming, which remains largely unsolved in agentic RL~\cite{ref12}.}


\textcolor{black}{\subsection{System-Level Challenges}
}
\textbf{\textcolor{black}{Security and trust:}} Autonomy over the serving pipeline opens a new attack surface. The controller reconfigures split points, precision, and client selection, so a manipulated policy degrades every request it touches. Moreover, its full access to observations including bandwidth, queues, battery and personal preferences introduces additional risks of sensitive-information leakage. 
Since the computation runs on the local device, nodes require sufficient defenses for side-channel leakage, membership inference, and model inversion. Progress requires zero-trust orchestration, verifiable control decisions, and lightweight privacy-preserving learning at the device.

\vspace{0.1in}
\section{Conclusion}
\label{sec:conclusion}
This article reviews the deployment of large multimodal models (LMMs) at the network edge, with a focus on the challenges regarding 
memory, computing, communication, heterogeneity, and orchestration issues. 
We investigate representative solutions and highlight the trade-offs that they introduce across resource consumption, service quality, and deployment complexity.
We present agentic reinforcement learning (RL) as a promising framework for accelerating LMMs inference and learning over resource-constrained edge networks.
By formulating edge LMMs serving as a sequential decision-making problem, an agentic RL controller can jointly coordinate device capabilities, network conditions, workload characteristics, and service requirements. 
Leveraging mechanisms such as quantization, token budgeting, model splitting, federated client selection, cache management, and task scheduling, the controller can support adaptive and cooperative online control.
Future research shall investigate trustworthy control, lightweight and sample-efficient policy updates, uncertainty-aware decision-making, and heterogeneity-tolerant designs. 

\section{Acknowledgment}
\label{sec:}
This work was supported by the US NSF grants 2146497, 2244219, 2315596, 2416872, 2548961, 2551417. 

\bibliographystyle{IEEEtran}
\bibliography{bib}

    \begin{IEEEbiographynophoto}
    {Zhuoyu Yao} (Student Member, IEEE) (zyao3@student.gsu.edu) received the B.S. degree from the College of Electronic and Information Engineering, Tongji University, Shanghai, China, in 2020 and the M.E. degree from the School of Electronic Information and Electrical Engineering, Shanghai Jiaotong University, Shanghai, China, in 2024, respectively. He is currently pursuing the Ph.D. degree in the Department of Computer Science at Georgia State University, Atlanta, GA 30303, USA. His current research interests lie in distributed learning, optimization mechanism and reinforcement learning for intelligent Internet-of-Things in wireless edge networks.
    \end{IEEEbiographynophoto}

    \begin{IEEEbiographynophoto}
    {Dong Yang} (Student Member, IEEE) (dyang26@student.gsu.edu) received the M.E. degree from the School of Computer and Control Engineering, Yantai University, Yantai, China, in 2023. He is currently pursuing the Ph.D. degree in the Department of Computer Science at Georgia State University, Atlanta, GA 30303, USA.
His research focuses on generative AI and distributed learning in wireless communications and intelligent networks.
    \end{IEEEbiographynophoto}

    \begin{IEEEbiographynophoto}
    {Yue Wang} (Senior Member, IEEE) (ywang182@gsu.edu) received the Ph.D. degree in communication and information system from Beijing University of Posts and Telecommunications, Beijing, China. He is currently an Assistant Professor with the Department of Computer Science, Georgia State University, Atlanta, GA, USA. 
    His interests include the areas of machine learning, signal processing, and wireless communications, with research focuses on trustworthy AI, distributed optimization and learning, compressed sensing, Internet of Things, NextG wireless techniques, and high-dimensional data analysis. He serves as Associate Editor for IEEE TRANSACTIONS ON SIGNAL PROCESSING and  IEEE TRANSACTIONS ON COMMUNICATIONS AND NETWORKING.
    \end{IEEEbiographynophoto}

    \begin{IEEEbiographynophoto}
    {Yingshu Li} (Fellow, IEEE) (yili@gsu.edu)  received the M.S. and Ph.D. degrees in computer science and engineering from the University of Minnesota, Twin Cities. She is currently a Professor with the Department of Computer Science at Georgia State University. Her research interests include AIoT, privacy-aware computing, and wireless networking. She is a recipient of the NSF CAREER Award. She has served as an Editor for ACM TRANSACTIONS ON SENSOR NETWORKS, IEEE TRANSACTIONS ON COMPUTERS, IEEE TRANSACTIONS ON NETWORK SCIENCE AND ENGINEERING, and IEEE INTERNET OF THINGS JOURNAL, and as General Chair and Program Chair for numerous international conferences.
    \end{IEEEbiographynophoto}

    \begin{IEEEbiographynophoto}
    {Zhipeng Cai} (Fellow, IEEE) (zcai@gsu.edu) received the B.S. degree from Beijing Institute of Technology and the M.S. and Ph.D. degrees from the University of Alberta. He is currently a Distinguished University Professor with the Department of Computer Science, Georgia State University, and the Director of the INSPIRE Center. His research expertise lies in the areas of resource management and scheduling, high-performance computing, privacy, networking, and big data. He serves as the Editor-in-Chief for High-Confidence Computing journal (Elsevier) and SN Computer Science (Springer); the Associate Editor-in-Chief for Big Data Mining and Analytics; an Area Editor for IEEE TRANSACTIONS ON VEHICULAR TECHNOLOGY and IEEE INTERNET OF THINGS JOURNAL; and an Editor for IEEE
TRANSACTIONS ON KNOWLEDGE AND DATA ENGINEERING, IEEE TRANSACTIONS ON WIRELESS COMMUNICATIONS, and IEEE TRANSACTIONS ON
COMPUTATIONAL SOCIAL SYSTEMS.
    \end{IEEEbiographynophoto}
    
\end{document}